\documentclass{article}

\usepackage{microtype}
\usepackage{graphicx}
\usepackage{subcaption}
\usepackage{booktabs} % for professional tables

\usepackage{hyperref}

\newcommand{\Nt}{N_{\rm train}}
\newcommand{\Nv}{N_{\rm val}}

\usepackage[preprint]{icml2027}

\usepackage{amsmath}
\usepackage{amssymb}
\usepackage{mathtools}
\usepackage{amsthm}

\usepackage[capitalize,noabbrev]{cleveref}

\theoremstyle{plain}

\theoremstyle{definition}

\theoremstyle{remark}

\usepackage[textsize=tiny]{todonotes}

\icmltitlerunning{Data-Computed Low-Order Predictors as Inductive Biases for Neural Network Training}

\begin{document}

\twocolumn[
  \icmltitle{Data-Computed Low-Order Predictors as Inductive Biases for \\
    Neural Network Training}

  % the [accepted] option to the icml2027 package.


  \icmlsetsymbol{equal}{*}

  \begin{icmlauthorlist}
    \icmlauthor{Andrei Constantin}{bham,ox}
    \icmlauthor{Andre Lukas}{ox}
    \icmlauthor{Luca A. Nutricati}{NE,IAIFI,ox}
  \end{icmlauthorlist}

  \icmlaffiliation{bham}{School of Mathematics, University of Birmingham, Birmingham, UK}
  \icmlaffiliation{ox}{Rudolf Peierls Centre for Theoretical Physics, University of Oxford, Oxford, UK}
  \icmlaffiliation{IAIFI}{NSF AI Institute for Fundamental Interactions, MIT, Cambridge, USA}
\icmlaffiliation{NE}{Department of Physics, Northeastern University, Boston, USA}

  \icmlcorrespondingauthor{Luca A. Nutricati}{luca.nutricati@physics.ox.ac.uk}

  \icmlkeywords{Machine Learning, ICML, inductive bias, neural network training}

  \vskip 0.3in
]



\printAffiliationsAndNotice{}  % no special notice (required even if empty)

\begin{abstract}
Neural networks are known to learn low-complexity components of a target function preferentially during training. Motivated by this observation, we ask whether such components can instead be estimated directly from labelled training data and supplied to the network before training. We construct a convolutional low-degree Hermite predictor, in which Hermite polynomials act on the principal components of local image patches, their responses are pooled spatially, and the resulting coefficients are fitted to the labelled training data by ridge regression. The predictor is incorporated as a frozen contribution to the logits of a neural network, which is trained to learn an additive correction. On MNIST, Fashion-MNIST, EuroSAT, and CIFAR-10, we systematically vary the amount of training data and network capacity. We find that the injected predictor gives the largest improvements in generalisation when data or capacity are limited, with the benefit diminishing or disappearing when both are abundant. On MNIST and Fashion-MNIST, the frozen predictor already captures much of the classification problem, whereas on EuroSAT and CIFAR-10 the neural network learns substantial further corrections. In limited-data regimes, Hermite-informed networks outperform weight decay and dropout, and their combination with data augmentation yields further improvements. In limited-capacity regimes, they also outperform knowledge-distillation baselines at comparable computational cost.

%Neural networks are known to learn the low-complexity components of a target function preferentially during training. Motivated by this observation, we ask whether these components can instead be computed directly from the training data and supplied to the network before training. We construct a low-complexity predictor from low-degree Hermite polynomials, with coefficients fitted to the labelled data by ridge regression, and incorporate it as a frozen component of the model, leaving the neural network to learn only the residual. On MNIST, Fashion-MNIST, EuroSAT and CIFAR-10, systematically varying the amount of training data and the capacity of the network shows that the injected predictor gives the largest gains when data or capacity are limited, and that its benefit vanishes only when both are abundant. On simple datasets the predictor captures most of the classification problem by itself, whereas on more complex ones it provides the network with a substantial head start on top of which it continues to learn. Comparison with established techniques for learning under limited data or model capacity shows that Hermite-informed networks outperform weight decay, dropout, and knowledge distillation, and can be combined with data augmentation to achieve the best performance in most of the regimes considered.
\end{abstract}

\section{Introduction}

Spectral properties of neural networks have been extensively studied, providing a useful perspective on their training dynamics and generalisation~\cite{rahaman2019spectral, cao2019towards, bordelon2020, basri2020frequency, belfer2024spectral, JohnXu2020}. A recurring observation is that simpler components of a target function tend to be learned before more complex ones, a phenomenon commonly referred to as spectral bias. The precise notion of complexity depends on the setting: it may refer, for example, to Fourier frequency, kernel eigendirections, or polynomial degree. Complementary work on neural-network inductive bias has shown that the parameter-to-function map can itself be strongly biased towards functions of low descriptional complexity~\cite{mingard2025deep}.

In supervised learning, a low-complexity approximation to the target can, at least in favourable cases, be estimated directly from labelled training data. This raises a natural question: if a useful low-complexity approximation to the target can be computed before neural-network training, is it advantageous to supply it explicitly to the predictor, rather than asking the network to learn the same structure from scratch?

The question has both approximation-theoretic and statistical aspects. For a given feature representation, the truncation order controls the expressivity of the low-complexity predictor: increasing it enlarges the approximation space, but also increases the amount of structure that must be estimated reliably from finite data. Its usefulness also depends on the choice of representation, since a feature family that captures a substantial and reproducible component of the target on one dataset need not do so on another. Finally, even when such a component can be estimated reliably, fixing it explicitly does not necessarily improve neural-network training: a sufficiently expressive network supplied with enough data may learn the same structure by itself. These considerations motivate our central hypothesis, namely that explicitly supplying a low-complexity predictor fitted from the data is most beneficial when the amount of training data or the capacity of the neural network is limited.

To test this hypothesis, we construct a low-complexity predictor using Hermite polynomials, with coefficients fitted to the labelled training data by ridge regression, and incorporate it as a frozen component of a neural-network predictor. The simplest construction is a truncated Hermite expansion of the target function, which provides the mathematical starting point for our approach. For image recognition, however, we use a convolutional construction designed to capture local image structure. This involves applying low-degree Hermite polynomials to the principal components of small image patches, using the same patch representation across spatial positions and averaging the resulting features over image regions. The resulting features are combined linearly, with coefficients fitted by ridge regression, to produce the class scores. The resulting predictor is added as a fixed contribution to the logits of a convolutional neural network, which is trained with cross-entropy loss to learn an additive correction.

We study this approach on MNIST, Fashion-MNIST, EuroSAT and CIFAR-10, systematically varying both the amount of training data and the width, and hence the trainable capacity, of the neural network. The convolutional Hermite predictor improves validation accuracy over most of the range considered, with the largest gains when data or network capacity are limited. When both constraints are relaxed, the advantage diminishes and can eventually disappear. The role of the frozen predictor also depends on the dataset. On MNIST and Fashion-MNIST, it already captures much of the classification problem, and the network typically provides only a small additional correction. On EuroSAT and CIFAR-10, the network makes a more substantial contribution, improving on the initial predictor while benefiting from the information it supplies.

We further compare Hermite injection with established techniques for learning under limited data or model capacity. In the limited-data regime, the Hermite-informed network outperforms weight decay and dropout, and its combination with data augmentation yields further improvements, particularly for small training sets. In the limited-capacity regime, we compare methods at a fixed neural-network width and account for the up-front computational cost of constructing the Hermite predictor. The injected network reaches the final accuracy of conventional training with approximately three times fewer operations on average, under the computational accounting used in our experiments. It also outperforms knowledge distillation, including a variant in which the same Hermite predictor is used as a teacher. This comparison suggests that the way in which the precomputed information is supplied to the network matters, in addition to the information itself.

The remainder of this paper is organised as follows. In Sec.~\ref{sec:rel_work}, we discuss related work. In Sec.~\ref{sec:meth}, we present the Hermite predictor, its convolutional realisation and its incorporation into neural-network training. In Sec.~\ref{sec:exp}, we study the gain provided by the injected predictor as a function of data and network capacity, and compare it with standard regularisation techniques and knowledge distillation. We conclude in Sec.~\ref{sec:concl}. Details of the experimental setups and the computational cost of the predictor are given in the appendices.

\section{Related works}
\label{sec:rel_work}

In a different setting, Spectral-Informed Neural Networks (SINNs)~\cite{yu2025spectral, yu2026spectral} incorporate spectral representations and tools from harmonic analysis into neural networks for solving partial differential equations (PDEs), with the aim of improving accuracy and computational efficiency. Our approach shares the broad motivation of incorporating explicit spectral structure into neural-network models, but addresses a different problem: we construct a low-degree predictor directly from labelled image data and incorporate its predictions as a fixed contribution to a neural network. The use of Hermite polynomials provides a concrete notion of low-degree structure, while the convolutional construction adapts the corresponding features to the spatial organisation of images.

Other approaches modify the input representation or the network architecture to alleviate spectral bias. Fixed sinusoidal encodings of input coordinates and periodic activation functions improve the ability of neural networks to fit high-frequency targets, particularly in low-dimensional regression problems~\cite{tancik2020fourier, sitzmann2020siren}. In these approaches, the feature representation or activation functions are specified independently of the target labels. By contrast, our construction uses the labelled training data to fit a predictor, whose outputs are then incorporated directly into the network.

Fixed feature representations for image classification provide another connection to our approach. Patch dictionaries, convolutional kernels and scattering transforms construct representations either from prior knowledge about images or directly from the data, without learning them by gradient descent~\cite{coates2011analysis, mairal2014convolutional, shankar2020neural, thiry2021patches}. In particular, fixed wavelet-based features have been used in place of the first layers of convolutional networks, with the remaining layers trained as usual, and have been found particularly effective when few training images are available~\cite{oyallon2017scaling}. In these approaches, the fixed representation provides features on which a classifier or the remaining network layers operate. Our construction differs in that we first fit a predictor to the labels using a fixed feature representation, and then incorporate its predictions as a frozen contribution to the logits of a neural network receiving the original input. We also keep the polynomial truncation order deliberately low, since our aim is not to construct the richest possible standalone predictor, but to investigate whether supplying a precomputed low-degree component improves neural-network learning when data or trainable capacity are limited.

Hybrid predictors combining additively structured models with neural networks provide another point of comparison. Wide \& Deep learning~\cite{cheng2016wide} combines a linear model with a deep neural network, with both components trained jointly. More closely related are theory-based residual neural networks~\cite{wang2021theory}, which combine a structured discrete-choice model with a neural correction and also consider sequential training, in which the structured component is fitted before the neural network. Our approach differs in the construction and role of the fixed predictor: rather than starting from a domain-specific model, we compute a low-degree convolutional Hermite predictor directly from labelled image data by ridge regression and incorporate it as a frozen contribution to the network's logits. We then investigate systematically when this explicit precomputation is advantageous, varying both the amount of training data and the trainable network capacity, and comparing it with standard regularisation techniques and knowledge distillation.

A complementary approach to improving training efficiency is to modify the optimisation algorithm itself. For example, singular value descent~\cite{Bright-Thonney:2026tlr} uses a truncated singular-value decomposition of the loss Jacobian to construct neural-network parameter updates. Our approach instead modifies the predictor by supplying a precomputed low-degree component, while retaining a standard optimisation algorithm.

Finally, one of the regimes in which the Hermite predictor is most useful is that of small training sets, where the performance of networks trained from scratch has been studied systematically and found to depend strongly on regularisation~\cite{brigato2020, barz2020deep}. The Hermite predictor requires neither pre-training nor auxiliary data, being constructed directly from the available training set. Its ridge parameter and logit scale are selected using training data alone, without tuning them on the external validation set.

\section{Methodology}
\label{sec:meth}

We begin by introducing a low-complexity predictor constructed from a truncated Hermite expansion, which provides the mathematical starting point for our approach. We then extend this construction to image classification by applying Hermite polynomials to local image patches and combining their responses across spatial regions. This convolutional construction is used throughout our experiments, while the simpler formulation clarifies the underlying idea of estimating low-degree structure directly from labelled training data and incorporating it into a neural-network predictor.

\subsection{The Hermite predictor}

We consider supervised learning tasks with training data $(x^{(s)},y^{(s)})_{s=1}^{\Nt}$, where $x^{(s)}\in\mathbb{R}^{d_{\rm in}}$ is an input vector and $y^{(s)}=f(x^{(s)})\in\mathbb{R}^{d_{\rm out}}$ is its target. To construct a low-complexity approximation of the target function, we work in the weighted space $L_w^2(\mathbb{R}^{d_{\rm in}};\mathbb{R}^{d_{\rm out}})$, with Gaussian weight $w(x)=\exp(-x\cdot x)$. The Hermite polynomials form an orthonormal basis of the corresponding scalar-valued space and can be applied componentwise to vector-valued functions.
In particular, writing $x=(x_1,\ldots,x_{d_{\rm in}})$, the multi-dimensional Hermite polynomials are defined as
\begin{equation}
    h_n(x) ~\equiv~ \frac{1}{\gamma_n} \prod_{j=1}^{d_{\rm in}} H_{n_j}(x_j) \, ,
\end{equation}
where the one-dimensional Hermite polynomials and the normalisation constant are respectively defined as
\begin{equation}
    H_{n_j}(x_j) ~=~ (-1)^{n_j} e^{x_j^2} \frac{d^{n_j}}{dx_j^{n_j}} e^{-x_j^2} \, , \qquad \gamma_n^2 \equiv \pi^{d_{\rm in}/2} 2^{|n|} n! \, .
\end{equation}
Here $n=(n_1,\ldots,n_{d_{\rm in}})$ is a multi-index, with $|n|=n_1+\cdots+n_{d_{\rm in}}$ and $n!=n_1!\cdots n_{d_{\rm in}}!$. Introducing the scalar product
\begin{equation}
    \langle g,h\rangle_w ~=~ \int_{\mathbb{R}^{d_{\rm in}}} g(x)\,h(x)\,e^{-x\cdot x}\,{\rm d}x \, ,
\end{equation}
we can expand the target function as
\begin{equation}
    f(x) ~=~ \sum_{n\in\mathbb{Z}_+^{d_{\rm in}}} \alpha_n^{\rm proj}\,h_n(x) \, ,
    \label{eq:Hermite_exp}
\end{equation}
where the expansion coefficients are given by
\begin{equation}
    \alpha_n^{\rm proj} ~=~ \langle f,h_n\rangle_w ~=~ \int_{\mathbb{R}^{d_{\rm in}}} f(x)\,h_n(x)\,e^{-x\cdot x}\,{\rm d}x \, .
    \label{eq:alpha_n}
\end{equation}

In a supervised learning setting, however, $f$ is only known through its values on the training samples, which are drawn from the data-generating distribution $\mu$. These samples can be used to approximate the integrals in Eq.~\eqref{eq:alpha_n} via Monte Carlo integration, provided one has access to the input density $\mu$. Indeed, since the samples are distributed according to $\mu$, each contribution in the empirical average must be reweighted by $e^{-x\cdot x}/\mu(x)$ to recover the desired integration measure. If, however, the input distribution is well approximated by the Gaussian distribution proportional to $e^{-x\cdot x}$, this ratio is approximately constant. In this case, the Hermite projection coefficients can be estimated, up to a normalisation factor, by empirical averages over the training set.

Although these empirical averages provide a natural estimate of the Hermite coefficients under the Gaussian approximation, the Hermite features need not be exactly orthogonal on a finite training set. We therefore determine their coefficients jointly by ridge regression, which accounts for correlations between the features and regularises their estimation from finite data. For a fixed truncation order $T$, we construct
\begin{equation}
    f_{\rm H}(x) ~=~ \sum_{|n|\leq T} \alpha_n\,h_n(x) \, ,
    \label{eq:wi_pred}
\end{equation}
where $\{\alpha_n\}_{|n|\leq T}$ are determined by 
\begin{equation}
    \min_{\alpha}\,\left( \sum_{s=1}^{\Nt} \left\|f_{\rm H}(x^{(s)})-y^{(s)}\right\|^2 +\lambda\sum_{|n|\leq T}\|\alpha_n\|^2 \right)\, .
    \label{eq:ridge_reg}
\end{equation}
Here $\|\cdot\|$ denotes the usual Euclidean norm. The ridge parameter $\lambda$ stabilises the inversion of the Gram matrix, especially when the number of retained Hermite features is comparable to the number of training samples.

The fitted coefficients $\alpha_n$ do not in general coincide with the Hermite projection coefficients $\alpha_n^{\rm proj}$. Under the Gaussian approximation of the input distribution, the unregularised least-squares coefficients approach the corresponding Hermite projections as the number of training samples increases. For finite datasets, however, the empirical feature Gram matrix need not be diagonal, and ridge regularisation further modifies the fitted coefficients. In what follows, $\alpha_n$ will always denote the coefficients determined from the training data by Eq.~\eqref{eq:ridge_reg}.

\subsection{Convolutional Hermite predictor}
\label{sec:conv_hermite}

The Hermite predictor constructed in Eq.~\eqref{eq:wi_pred} treats the input image as a whole, without explicitly exploiting its spatial structure. Nevertheless, we find that this simple construction already achieves good classification accuracy on datasets such as MNIST, Fashion-MNIST, and EuroSAT. Its performance is more limited on CIFAR-10, where much of the information required for classification is encoded in local image features that a global representation may fail to capture. This motivates the introduction of a convolutional Hermite predictor, designed to exploit the spatial structure of images while retaining the basic idea of computing a low-degree predictor directly from labelled training data.

The convolutional features are constructed in three steps. In what follows, $x$ denotes a complete input image, and an \emph{image patch} is a square region of $p\times p$ pixels, including all colour channels.

\begin{enumerate}
    \item \textbf{Construction of a fixed patch basis.} 
We sample a total of $M$ image patches from the training set. For each patch, we independently select a training image uniformly at random, and then choose a spatial position uniformly within that image. Thus, the same image may contribute multiple patches, but the number sampled from each image is not fixed.
Each patch is flattened into a vector of length $cp^2$, where $c$ is the number of image channels, and contrast-normalised by subtracting its mean pixel value and dividing by its standard deviation. The resulting vectors form an $M\times cp^2$ matrix, whose first $d_{\rm PCA}$ principal components define a fixed basis. In our experiments, we use $p=5$ and approximately $M=10^5$ sampled patches to construct this basis.

    \item \textbf{Projection of image patches.} Each image $x$ is scanned with a $p\times p$ sliding window of stride one, so that neighbouring patches overlap. At every window position $j$, the corresponding patch is flattened, contrast-normalised in the same way, and projected onto the fixed PCA basis, giving a vector $z_j(x)\in\mathbb{R}^{d_{\rm PCA}}$. The same PCA basis is used at every position, analogously to applying shared convolutional filters. Unlike an ordinary linear convolution, however, this operation includes the contrast normalisation of individual patches.

    \item \textbf{Construction of Hermite features.} We partition the set of window positions into $G\times G$ spatial regions $B_b$, with $b=1,\ldots,G^2$. For each region, we evaluate the Hermite polynomials of total degree $|n|\leq T$ on the PCA coordinates $z_j(x)$ and average their values over all window positions belonging to that region.
\end{enumerate}

The resulting features of the complete image $x$ are therefore
\begin{equation}
    \phi_{nb}(x) ~=~ \frac{1}{|B_b|}\sum_{j\in B_b}h_n(z_j(x)) \, .
    \label{eq:phi}
\end{equation}
This mirrors the average pooling step of a convolutional neural network. Since the degree-zero Hermite feature is constant and identical in all regions, it needs to be included only once. The predictor is thus constructed as
\begin{equation}
    f_{\rm H}(x) ~=~ \alpha_0+\sum_{b=1}^{G^2}\sum_{1\leq |n|\leq T}\alpha_{nb}\,\phi_{nb}(x) \, ,
    \label{eq:conv_predictor}
\end{equation}
where the coefficients $\alpha_0$ and $\alpha_{nb}$ are determined by ridge regression as in Eq.~\eqref{eq:ridge_reg}, using the features $\phi_{nb}$ in place of~$h_n$. 
The total number of features per image is denoted by $N_F$, including the constant Hermite feature only once.

In all our experiments, we use quadratic truncation, $T=2$, and a $3\times3$ grid of spatial regions, $G=3$. We retain $d_{\rm PCA}=16$ principal components for MNIST and Fashion-MNIST, and $d_{\rm PCA}=32$ for EuroSAT and CIFAR-10. These choices give $1{,}369$ and $5{,}041$ Hermite features per image, respectively. Further implementation details, including the selection of the ridge parameter, are given in Appendix~\ref{app:details}.

\subsection{Residual learning}

The method can be applied with either squared-error or cross-entropy loss, defined by
\begin{align*}
    {\cal L}_{\rm MSE}(\theta) ~&=~ \sum_{s=1}^{\Nt} \left\| f_{\rm H}(x^{(s)})+f_\theta(x^{(s)})-y^{(s)} \right\|^2 \, , \nonumber \\
    {\cal L}_{\rm CE}(\theta) ~&=~ -\sum_{s=1}^{\Nt} y^{(s)} \cdot \log p_\theta(x^{(s)}) \, , \nonumber \\[0.1cm]
    & ~~~~~~~~~~~~~{\rm with}~~ p_\theta(x) ~=~ \sigma\left(f_\theta(x) + \tau\, f_{\rm H}(x)\right) \, ,
\end{align*}
where $f_\theta(x)$ denotes the unnormalised outputs (logits) of the neural network, $\sigma$ is the softmax function and the logarithm acts componentwise. In the cross-entropy formulation, which we use throughout the paper, we introduce an additional parameter $\tau$ to calibrate the scale of the Hermite predictor. Since the predictor is fitted to one-hot labels by ridge regression, its outputs are not necessarily on a suitable logit scale for cross-entropy training (Appendix~\ref{app:details} contains details on how this parameter is chosen in the experiments below).

The neural network is initialised such that $f_\theta(x)=0$ at the beginning of training, by setting the parameters of its last layer to zero. In the squared-error case, the neural network is trained against the residual target $y^{(s)}-f_{\rm H}(x^{(s)})$. In this sense, the precomputed Hermite predictor supplies an initial approximation to the target, and the neural network learns a correction to it. Similarly, in the cross-entropy case, training starts from the calibrated Hermite predictor, and the network learns a correction in logit space. The predictor is constructed once, before training, at a cost that grows linearly with the number of training samples for a fixed feature dimension and is independent of the size of the neural network; details on its computational cost are given in Appendix~\ref{app:cost}.

%In principle, one can go further. At each training step, the Hermite coefficients $a_n(\theta)$ of the neural-network residual can be computed and the components with $|n|\leq T$ can be subtracted from $f_\theta$. This forces the trainable network to remain orthogonal to the injected low-mode subspace and therefore explicitly favours the learning of higher modes. {\color{red} Check whether the following sentence will still be true after rewriting the paper.} We explore this orthogonal-residual variant in the experiments below. Its drawback is computational: the coefficients $a_n(\theta)$ must be recomputed during training, which adds the cost of a Hermite projection at each update.

\section{Experiments}
\label{sec:exp}

We now investigate whether, and under which conditions, incorporating the Hermite predictor improves neural-network performance. To this end, we systematically vary the amount of training data and the capacity of the network, measuring the best validation accuracy achieved on four image-classification datasets: MNIST, Fashion-MNIST, EuroSAT, and CIFAR-10. As stressed above, for consistency, we shall use the convolutional Hermite predictor of Sec.~\ref{sec:conv_hermite} on all the datasets. We choose quadratic truncation, $T=2$, cross-entropy loss, and convolutional neural networks (CNNs). We compare the Hermite-injected network with the same network trained in the conventional way.

\begin{figure*}[h!]
\centering
\includegraphics[width=\textwidth]{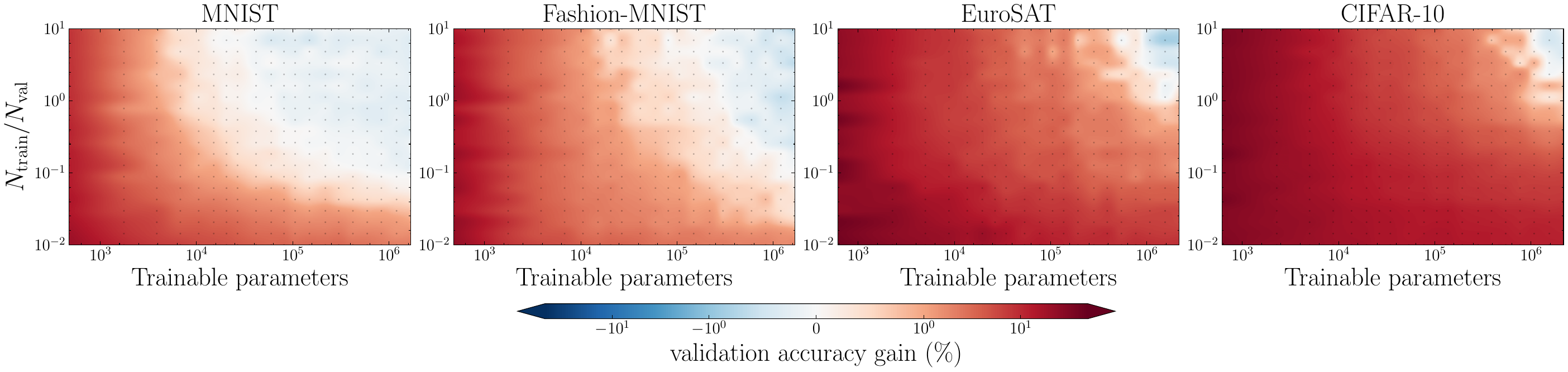}
\caption{Validation-accuracy gain of the Hermite-injected CNN over conventional training, in percentage points and averaged over seeds, as a function of the number of trainable parameters and of the ratio $\Nt/\Nv$.}
\label{fig:gain_maps}
\end{figure*}

For MNIST, Fashion-MNIST and CIFAR-10, we use the predefined training sets as fixed pools of images. For EuroSAT, which has no official train/test split, we use the full dataset of $27{,}000$ images. Each pool is randomly divided into a training set of $\Nt$ images and a validation set containing the remaining $\Nv$ images. We consider 20 values of the ratio $\Nt/\Nv$, logarithmically spaced between $0.01$ and $10$. The capacity of the network is varied through its width~$w$: the CNN consists of two convolutional layers with $w$ and $2w$ channels and a fully connected layer of width $4w$, with 20 widths between $1$ and $64$, so that the number of trainable parameters ranges from about $5\times10^2$ to $2\times10^6$. The convolutional Hermite predictor uses patches of $5\times5$ pixels. All networks are trained with Adam, each configuration is repeated for three seeds, and for each run we record the best validation accuracy over epochs. The gain shown in Fig.~\ref{fig:gain_maps} is the difference, in percentage points, between the best validation accuracies obtained with and without the injection of the Hermite low modes, averaged over seeds. The full experimental setup is given in Appendix~\ref{app:details}.

\begin{figure*}[h!]
\centering
\includegraphics[width=\textwidth]{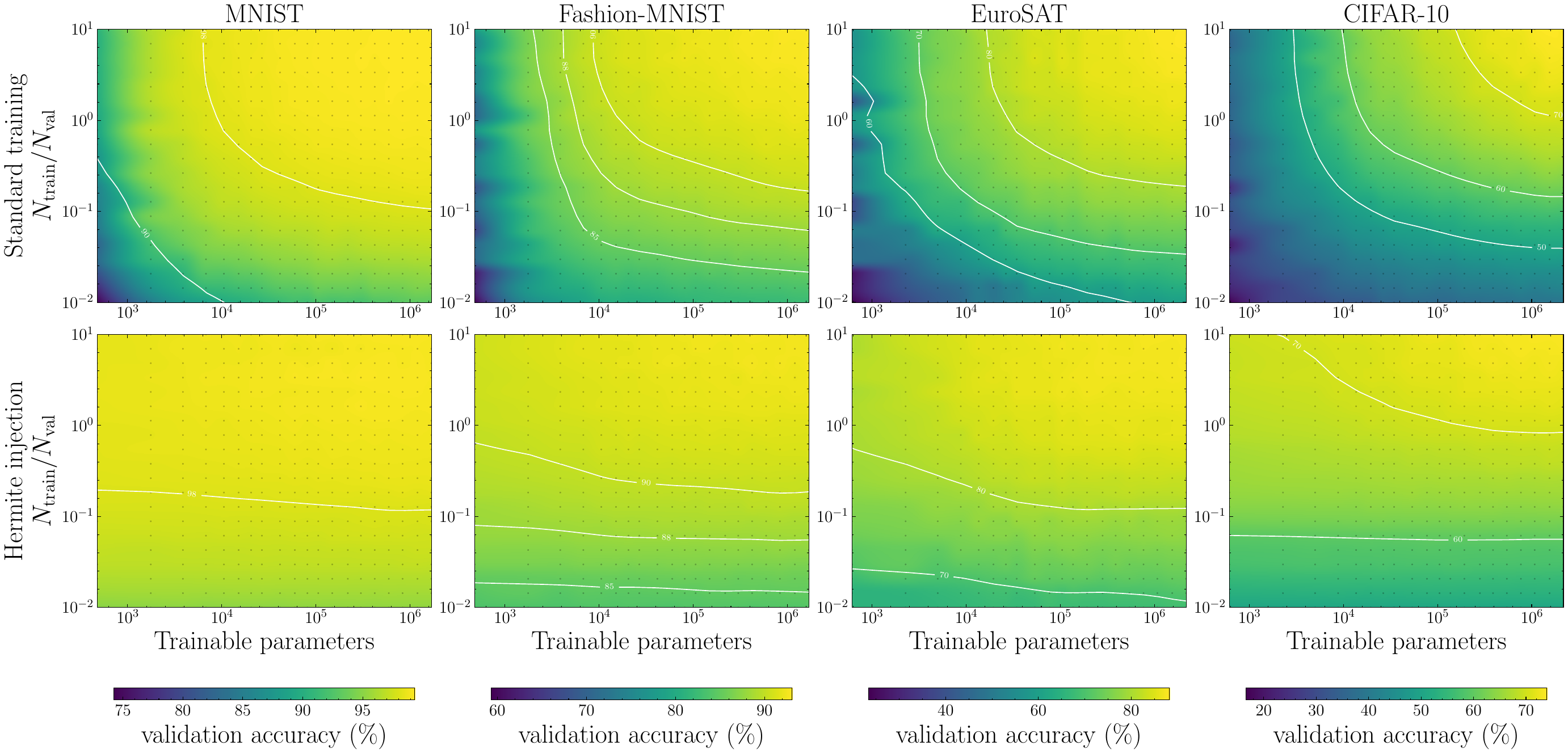}
\caption{Best validation accuracy, in percent and averaged over seeds, for conventional training (top) and for training with injected Hermite low modes (bottom), as a function of the number of trainable parameters and of the ratio $\Nt/\Nv$. The colour scale is shared within each column, and the white lines are iso-accuracy contours.}
\label{fig:accuracy_maps}
\end{figure*}

The gain maps are shown in Fig.~\ref{fig:gain_maps}. The gain is  largest when the network is narrow and the training set is small, decreasing as either of them grows. Two regimes can be distinguished. When the capacity of the network is limited, the gain remains large for all training-set sizes, and it reaches its largest values for the narrowest networks. When the amount of data is limited, the gain persists even for the widest networks, and it is more pronounced on EuroSAT and CIFAR-10 than on MNIST and F-MNIST. When both constraints are relaxed, the gain vanishes, and for the widest networks trained on the largest training sets conventional training becomes marginally better.

While Fig.~\ref{fig:gain_maps} quantifies the improvement obtained from Hermite injection, Fig.~\ref{fig:accuracy_maps} shows the absolute accuracies of the two methods and how the amount of data and network capacity required to reach a given accuracy changes.
%The absolute accuracies in Fig.~\ref{fig:accuracy_maps} make the effect of the injection even more apparent. 
With conventional training, the iso-accuracy lines run diagonally: reaching a given accuracy requires both enough data and enough parameters. With Hermite injection, these lines shift towards smaller networks and smaller training sets and become nearly horizontal. The injected low modes therefore substantially enlarge the region in which a given accuracy is attained, allowing small networks trained on few examples to perform as well as much larger ones.

It is instructive to separate the contribution of the frozen Hermite predictor from that of the neural network. On MNIST and F-MNIST, the convolutional Hermite predictor alone already reaches accuracies close to the best ones in the maps, and the network adds a correction of one to two percentage points on top of it. This should not be read as a limitation of the residual learning, but rather as a consequence of the predictor being well suited to these datasets. Their images contain centred objects, whose class information is largely tied to fixed positions in the image and can already be captured by a Hermite predictor computed on the whole image, that is, by a single patch covering it. Combining many local patches over a grid of regions yields a predictor that solves most of the classification problem by itself, leaving little for the network to learn. On EuroSAT and CIFAR-10, where the class information is local and can appear anywhere in the image, the predictor provides the network with a head start, on top of which the network continues to learn. This is most evident on EuroSAT, where the network improves on the frozen predictor by up to $15$ percentage points. In all cases, the combined model outperforms the network trained without the injected low modes, except for the widest networks trained on the largest training sets, where the two are comparable.

Since the gain is concentrated in the regimes of limited data and limited capacity, these are also the regimes in which standard regularisation techniques and techniques for small networks are commonly employed. In the next sections we compare the Hermite predictor with them.

\subsection{Comparison with standard regularisation techniques in the limited-data regime}
\label{sec:regularisation}

Let us compare the Hermite-informed neural network with various regularisation methods employed for limited data availability: weight decay, dropout, data augmentation and the combination of the three. Since data augmentation and the Hermite predictor encode different kinds of prior information, the former imposing hand-designed invariances of the task and the latter extracting low-complexity structure directly from the labelled data, we also consider their combination.

The networks are now evaluated on a separate test set, while a fixed validation set is used to select the training epoch, chosen at the best validation accuracy, and to optimise the regularisers. The weight-decay coefficient and the dropout probability are optimised on the validation set separately for each dataset and training-set size, whereas the Hermite predictor is constructed as in Sec.~\ref{sec:exp}, using the training set only. When it is combined with data augmentation, the predictor is evaluated on every augmented image. To separate the effect of limited data from that of limited capacity, which is addressed in Sec.~\ref{sec:regularisation_2}, we consider for each dataset a CNN of adequate capacity, namely the narrowest one whose conventionally trained accuracy on the full pool lies within one percentage point of that of the widest network of Fig.~\ref{fig:accuracy_maps}. This is the regime in which the regularisers are most effective, and therefore the most demanding test for the Hermite predictor.

\begin{figure*}[h!]
\centering
\includegraphics[width=\textwidth]{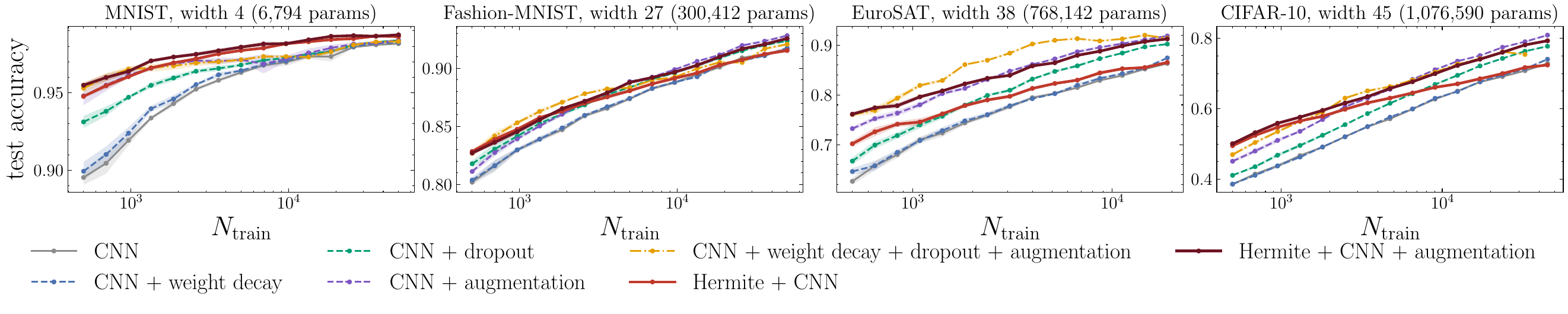}
\caption{Test accuracy, at the epoch of best validation accuracy, as a function of the number of training images, for training-set sizes ranging from $500$ images to the largest available training split. The test set is the official one for MNIST, F-MNIST and CIFAR-10, and a fixed $20\%$ of the images for EuroSAT, which has no official split. A fixed validation set of $10{,}000$, $10{,}000$, $2{,}700$ and $5{,}000$ images, respectively, is drawn from the remaining images, and the training sets are taken from the rest. The lines show the mean over five seeds and the shaded bands the standard error. The width of the CNN and its number of trainable parameters are given in the panel titles. Data augmentation consists of random translations by at most two pixels and rotations by at most $10^\circ$ for MNIST, horizontal flips combined with translations by one pixel for F-MNIST, the eight symmetries of the square for EuroSAT, and random crops after padding by four pixels combined with horizontal flips for CIFAR-10.}
\label{fig:regularisation}
\end{figure*}

The results are shown in Fig.~\ref{fig:regularisation}. For small training sets, the Hermite predictor yields the best model on all four datasets. On its own, the Hermite-informed CNN outperforms weight decay and dropout on every dataset, by a wide margin on CIFAR-10, where it also outperforms data augmentation and the combination of all three regularisers. This is remarkable, since the predictor is computed in closed form from the training set and requires neither hand-designed invariances nor the tuning of any hyperparameter on the validation set. On MNIST, the advantage persists over the whole range of training-set sizes: the Hermite-injected network outperforms weight decay and dropout at every size, and its combination with data augmentation gives the best model throughout.

The Hermite predictor and data augmentation turn out to be complementary. Adding the predictor to data augmentation improves on augmentation alone for small training sets on all four datasets, and over the whole range on MNIST, since the two techniques supply information of different nature: the low-complexity structure of the labels on the one hand, and the invariances of the task on the other. As the training set grows, the benefit of the injected low modes decreases, and on F-MNIST, EuroSAT and CIFAR-10 data augmentation, alone or combined with weight decay and dropout, eventually yields the best model, with the combination of Hermite injection and augmentation remaining close to it. This is expected, since the invariances imposed by data augmentation, such as the symmetry of satellite images under rotations and reflections, are known a priori and are not captured by a low-degree predictor computed from the data, and it is in agreement with the gain maps of Sec.~\ref{sec:exp}, which show that the benefit of the injected low modes vanishes when both the amount of data and the capacity of the network are large. 

\subsection{Comparison with standard techniques in the limited-capacity regime}
\label{sec:regularisation_2}

Knowledge distillation~\cite{hinton2015distilling} is a transfer-learning technique in which a large neural network is used to train a smaller one. In this section we fix a limited-capacity network and compare Hermite injection against two forms of distillation into it. In the standard setting, a wide teacher is first trained on the same data, and the small network is then trained to reproduce its softened output probabilities, which convey how the teacher distributes its confidence among the classes, in addition to the labels. The second form uses the Hermite predictor itself as the teacher, rather than injecting it; this separates the information the predictor carries from the way in which it is supplied to the network.

To isolate the effect of limited network capacity from that of limited training data, we use a fixed, relatively large training set for each dataset, containing $50{,}000$ images for MNIST and Fashion-MNIST, $18{,}900$ for EuroSAT, and $45{,}000$ for CIFAR-10, with separate validation and test sets. For each dataset, the CNN width, and hence the number of trainable parameters, is kept fixed across the methods being compared. Since the Hermite predictor introduces additional coefficients, which are fitted by ridge regression and then frozen during neural-network training, comparing the methods at a fixed number of trainable CNN parameters alone would not account for its additional cost. We therefore compare them at equal computational budgets, measured by the cumulative number of floating-point operations required for training, including the construction of the predictor. The distillation hyperparameters are optimised to maximise validation accuracy. Further details on distillation and the up-front computational cost of the Hermite predictor are given in Appendices~\ref{app:lim_cap_details} and \ref{app:cost}, respectively.

%In order to isolate the effect of capacity from that of the amount of data, all networks are now trained on the full pool of each dataset, with a fixed number of trainable parameters. Since the Hermite predictor adds its own parameters to the model, which are not trained but must be constructed from the data, comparing the methods at equal number of trainable parameters alone would not account for its cost; we therefore compare them at equal computational cost, measured by the number of floating-point operations required by training, including the construction of the predictor. Distillation hyperparameters have been optimised to maximise the validation accuracy. Details on distillation and on the up-front computational cost of the Hermite predictor are in Appendix~\ref{app:lim_cap_details}.

\begin{figure*}[h!]
\centering
\includegraphics[width=\textwidth]{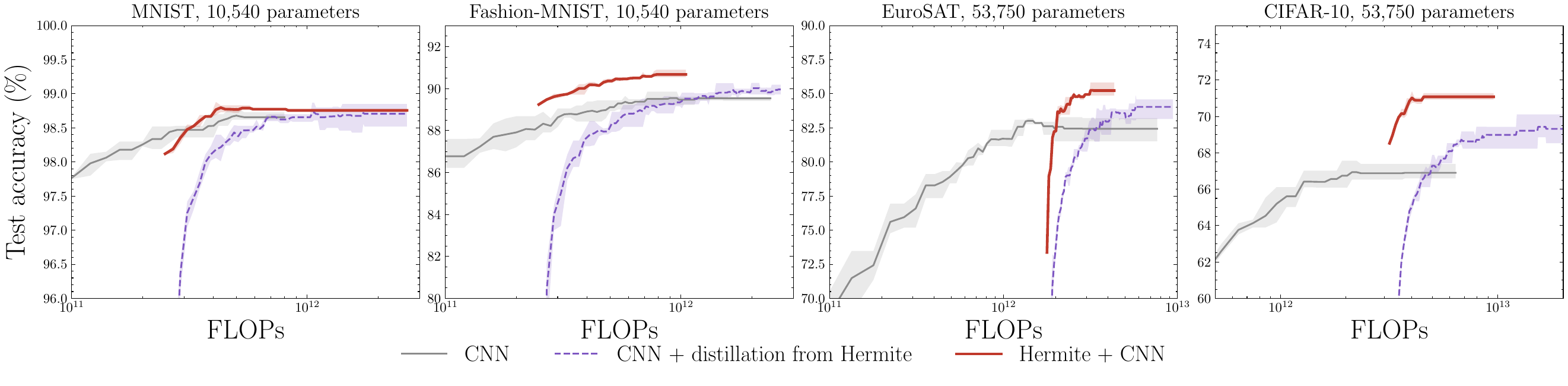}
\caption{Test accuracy, at the epoch of best validation accuracy reached so far, as a function of the cumulative number of floating-point operations, at fixed network capacity, with the networks trained on all the images not used for validation or testing, with the same split as in Fig.~\ref{fig:regularisation} ($50{,}000$ images for MNIST and F-MNIST, $18{,}900$ for EuroSAT and $45{,}000$ for CIFAR-10). Each multiply-accumulate operation is counted once, and a training step costs three times the forward pass; for the methods that use the Hermite predictor, its construction cost (Appendix~\ref{app:cost}) is paid before the first epoch. The hyperparameters of distillation have been optimised on the validation set, and those of the Hermite predictor selected by cross-validation on the training set; the cost of these selections has not been included. The lines show the mean over three seeds and the shaded bands the range.}
\label{fig:capacity}
\end{figure*}

The results are shown in Fig.~\ref{fig:capacity}. On all four datasets, once the cost of the predictor has been paid, the Hermite-informed network reaches a higher accuracy than the other methods at almost every computational budget, and it reaches the final accuracy of the conventionally trained CNN with three times fewer operations on average. When the low modes are injected, the network exploits them from the very beginning of training: its accuracy starts from that of the predictor and improves on it within the first epochs, instead of first having to learn the low modes from the data. This is most evident on EuroSAT, where the test accuracy improves by about nine percentage points within the first five epochs. The convolutional low modes therefore act as an inductive bias on which the training dynamics builds seamlessly. 
The Hermite predictor thus supplies part of the structure of the classification problem from the outset, allowing the network to focus its learning on improving the combined predictor rather than having to recover all this structure through gradient-based training.
%The network does not need to rediscover the low modes from the data, nor to compete with them: its parameters are devoted from the outset to the residual structure that the predictor cannot capture. 

Distilling the Hermite predictor into the network, instead of injecting it, improves on conventional training, but remains below the Hermite-informed CNN at all budgets, and reaches its best accuracy only after longer training. Since the two approaches use exactly the same information, this shows that the way in which the low modes are supplied to the network is essential: fixing them in the logits relieves the network of the need to represent them, whereas using them as soft targets still requires the network to devote part of its limited capacity to reproducing them.

Distillation from a wide teacher, a CNN with $64$ channels trained conventionally on the same data, is not shown in Fig.~\ref{fig:capacity}, since training the teacher alone requires between $40$ and $1{,}200$ times more operations than constructing the Hermite predictor, and the corresponding curves would lie far outside the plotted range. Even disregarding this cost, it does not exceed the accuracy of the Hermite-injected network on any of the four datasets.

\section{Conclusions}
\label{sec:concl}

In this work, we have investigated whether the low-complexity components of the target function can be computed directly from the training data and incorporated into a neural-network predictor before training. Using Hermite polynomials as a concrete basis, we fitted a low-degree predictor to the labelled data and used it as a frozen component of the model, leaving the neural network to learn the residual contribution. For images, the convolutional Hermite predictor, in which the polynomials act on the principal components of small patches shared across positions, provides an effective realisation of this idea on all the datasets considered, from MNIST to CIFAR-10.

Systematically varying the amount of training data and the capacity of the network, we have found that the injected predictor improves the accuracy of the network over most of the range of data and capacity considered. The gain is largest when data or capacity are limited, and it vanishes only when both are abundant, in agreement with our central hypothesis. With Hermite injection, the accuracy depends only weakly on the size of the network, so that small networks trained on few examples reach accuracies that conventionally trained networks attain only with considerably more parameters and data. The role of the predictor depends on the dataset. On MNIST and Fashion-MNIST, it captures most of the classification problem by itself, and the network adds a small correction on top of it. On EuroSAT and CIFAR-10, it provides the network with a head start, on top of which the network continues to learn and improves on the frozen predictor.

In the limited-data regime, the Hermite predictor outperforms weight decay and dropout on all four datasets, and, for small training sets, it yields the best model, on its own on CIFAR-10 and in combination with data augmentation on the other datasets. More importantly, our experiments show that it is complementary to data augmentation. The Hermite predictor supplies information extracted directly from the labelled data, namely the low-complexity structure of the classification problem, which is not captured by techniques that constrain the parameters of the network or impose hand-designed invariances. In the limited-capacity regime, comparing the methods at equal computational cost, including the construction of the predictor, Hermite injection reaches the final accuracy of conventional training with several times fewer operations, since the network builds on the injected low modes from the very first epochs instead of having to learn them. It also outperforms knowledge distillation from a wide teacher network, whose training is orders of magnitude more expensive than the construction of the predictor. Distilling the Hermite predictor itself into the network, instead of injecting it, is less effective, which shows that the way in which the information is supplied to the network matters as much as the information itself.

These results also clarify the limitations of the approach. Injecting low modes is not expected to improve neural-network training universally: for sufficiently wide networks trained on large datasets, the advantage disappears, and data augmentation, which encodes invariances known a priori, eventually performs better. One possible explanation is that the dynamics of the different basis components are coupled through the neural-network parametrisation: gradient descent in parameter space does not correspond to independent optimisation of the individual Hermite coefficients. 
Fixing the Hermite contribution therefore changes the optimisation problem, although the neural network remains free to learn components that overlap with it. When data or capacity are scarce, this modification can be beneficial, since the network starts from a useful approximation already fitted to the training data.
% Fixing part of the predictor therefore changes the optimisation problem and prevents the network from jointly adapting its low- and higher-order components. When data or capacity are scarce, this restriction is beneficial, since the network does not have to devote part of its resources to recovering structure that has already been supplied. 
For a sufficiently expressive network trained with enough data, however, the freedom to co-adapt these components may instead be advantageous. Understanding this interaction more systematically would be an interesting direction for future work.

Finally, the use of Hermite polynomials in this work should be regarded as a concrete realisation of the method rather than an essential ingredient. The need for a convolutional construction on images shows that the effectiveness of the approach depends on how well the chosen representation captures the relevant low-complexity structure of the data. Natural next steps are to explore other bases and representations, to develop criteria for choosing them for a given dataset, and to test the construction with deeper architectures and larger datasets. More broadly, our results suggest that when a low-complexity component of the target can be computed directly from the training data, incorporating it explicitly into the predictor provides a useful inductive bias, particularly when data or model capacity are limited.

\section*{Acknowledgments}

AC and LAN acknowledge support from the Royal Society under grant DHF/R1/231142, which funded most of LAN's contribution to this project. AL acknowledges support from the STFC consolidated grant ST/X000761/1. LAN also acknowledges support from the Simons Collaboration Grant on the ``Physics of Learning and Neural Computation''. We thank Jonathan Patterson for his assistance with Hydra, the Oxford Theoretical Physics computing cluster, and Lucas T.Y. Leung for valuable discussions during the early stages of this project.

\bibliographystyle{unsrtnat}
\bibliography{paper}

\appendix
\onecolumn

\section{Details on the experimental setups}
\label{app:details}

In this appendix, we collect the details required to reproduce the results shown in Figs.~\ref{fig:gain_maps} and \ref{fig:accuracy_maps}. We begin with the construction of the convolutional Hermite predictor. The fixed PCA basis is computed from approximately $M=10^5$ image patches of size $5\times5$ pixels, sampled at random positions from the training images. These sampled patches are used only to determine the basis, while the Hermite features are subsequently evaluated on all patches of each image. Each patch is contrast-normalised by subtracting the mean of its pixel values and dividing by their standard deviation.

The ridge parameter is defined relative to the scale of the Gram matrix,
\begin{equation}
    \lambda ~=~ \lambda_{\rm rel}\,
    \frac{{\rm tr}(\Phi^T\Phi)}{N_F} \, ,
\end{equation}
where $N_F$ is the total number of features per image and $\Phi\in\mathbb{R}^{\Nt\times N_F}$ is the matrix of Hermite features evaluated on the training images $x^{(s)}$, $s=1,\ldots,\Nt$. Its entries are $\Phi_{s,(n,b)}=\phi_{nb}(x^{(s)})$ for $1\leq |n|\leq T$ and $b=1,\ldots,G^2$, together with a single constant column $\Phi_{s,0}=1$. The relative coefficient $\lambda_{\rm rel}\in\{10^{-3},10^{-2},\dots,10^3\}$ is selected by five-fold cross-validation performed entirely within the training set, without using the separate validation set. More concretely, the training set is divided into five equal parts; for each candidate value, the predictor is fitted on four parts and evaluated on the remaining one, repeating the procedure for all five choices of the held-out part. We select the value that minimises the mean squared error between the predictions on the held-out images and their one-hot labels $y^{(s)}$. Finally, the logit scale $\tau$ is determined by minimising, over $\tau\in[10^{-1},10^4]$, the cross-entropy of the predictor alone, with logits $\tau f_{\rm H}(x)$, using the held-out predictions obtained during cross-validation, without involving the neural network.
Table~\ref{tab:setup} contains further details on the experimental setup of Figs.~\ref{fig:gain_maps} and \ref{fig:accuracy_maps}.

\begin{table}[h!]
\centering
\small
\begin{tabular}{lcccc}
\toprule
 & MNIST & F-MNIST & EuroSAT & CIFAR-10 \\
\midrule
\multicolumn{5}{l}{\bf{Data}} \\
Pool ($\Nt+\Nv$) & \multicolumn{2}{c}{$60{,}000$} & $27{,}000$ & $50{,}000$ \\
$\Nt$ & \multicolumn{2}{c}{$594$ -- $54{,}545$} & $267$ -- $24{,}545$ & $495$ -- $45{,}455$ \\
$\Nv$ & \multicolumn{2}{c}{$59{,}406$ -- $5{,}455$} & $26{,}733$ -- $2{,}455$ & $49{,}505$ -- $4{,}545$ \\
\midrule
\multicolumn{5}{l}{\bf{Network and training}} \\
Input channels & \multicolumn{2}{c}{$1$} & \multicolumn{2}{c}{$3$} \\
Width $w$ (20 values) & \multicolumn{4}{c}{$1$ -- $64$} \\
Trainable parameters & \multicolumn{2}{c}{0.5K -- 1.7M} & \multicolumn{2}{c}{0.6K -- 2.2M} \\
Epochs & \multicolumn{4}{c}{$400$} \\
\midrule
\multicolumn{5}{l}{\bf{Hermite predictor}} \\
$d_{\rm PCA}$ & \multicolumn{2}{c}{$16$} & \multicolumn{2}{c}{$32$} \\
$G$ & \multicolumn{4}{c}{$3$}  \\
$N_F$& \multicolumn{2}{c}{$1${,}$369$} & \multicolumn{2}{c}{$5${,}$041$} \\
$\lambda_{\rm rel}$ & \multicolumn{2}{c}{$10^{-3}$ -- $1$} & $10^{-2}$ -- $10$ & $10^{-1}$ -- $10$ \\
$\tau$ & $11.5$ -- $13.6$ & $8.0$ -- $9.4$ & $7.7$ -- $11.0$ & $8.3$ -- $12.1$ \\
\bottomrule
\end{tabular}
\caption{Setup of the gain maps of Figs.~\ref{fig:gain_maps} and \ref{fig:accuracy_maps}. Ranges for the training and validation set sizes correspond to the smallest and largest training sets, while those for trainable parameters correspond to the narrowest and widest networks. Common to all datasets: 20 ratios $\Nt/\Nv$ logarithmically spaced between $0.01$ and $10$, with the training and validation sets drawn from the pool at random; three seeds, each fixing both the split and the initialisation of the network; CNN with two $3\times3$ convolutional layers of $w$ and $2w$ channels, each followed by a ReLU activation and a $2\times2$ max-pooling layer, a fully connected layer of width $4w$ with ReLU activation, and the output layer; Adam with learning rate $10^{-3}$ and minibatches of $128$ images; cross-entropy loss; validation accuracy evaluated before training and after every epoch, and best validation accuracy over epochs; convolutional Hermite predictor with $5\times5$ image patches and quadratic truncation, $T=2$.}
\label{tab:setup}
\end{table}

\section{Computational cost of the Hermite predictor}
\label{app:cost}

The computational cost of constructing the Hermite predictor, which is required to produce Fig.~\ref{fig:capacity}, is estimated starting from the number of retained Hermite features. Each training image $x^{(s)}$ contains $P$ overlapping image patches, corresponding to the positions $j$ of the sliding window introduced in Sec.~\ref{sec:conv_hermite}. Each patch contains $D=cp^2$ pixel values, where $c$ is the number of image channels and $p$ is the patch width. After contrast normalisation, each patch is projected onto the $d_{\rm PCA}$ principal components, giving the coordinates $z_j(x^{(s)})$. Hermite polynomials of total degree $|n|\leq T$ are then evaluated on these coordinates and averaged over the $G\times G$ spatial regions $B_b$ to obtain the features $\phi_{nb}(x^{(s)})$. Counting the degree-zero Hermite feature only once, the total number of features per image is
\begin{equation}
    N_F ~=~ 1+G^2\left[\binom{d_{\rm PCA}+T}{T}-1\right]
    ~\simeq~ G^2\,\frac{d_{\rm PCA}^T}{T!} \, ,
\end{equation}
where the approximation applies in the regime $T\ll d_{\rm PCA}$. Computing the features of the training set requires $O\big(\Nt P[D\,d_{\rm PCA}+d_{\rm PCA}^T/T!]\big)$ operations, while constructing and solving the ridge regression problem of Eq.~\eqref{eq:ridge_reg}, using the feature matrix $\Phi$, requires $O(\Nt N_F^2)$ and $O(N_F^3)$ operations, respectively. The cost of computing the patch PCA basis is neglected in this estimate. The resulting computational cost is therefore
\begin{equation}
    O\left(N_F^3+\Nt N_F^2+\Nt P\left[D\,d_{\rm PCA}+\frac{d_{\rm PCA}^T}{T!}\right]\right) \, .
    \label{eq:cost}
\end{equation}

The non-convolutional version of the predictor involves only a single patch covering the whole image, corresponding to $P=1$ and $G=1$, with $D=d_{\rm in}$ the number of pixel values of the image and $d_{\rm PCA}$ the number of retained principal components. In this case, $N_F\simeq d_{\rm PCA}^T/T!$, and the last term in Eq.~\eqref{eq:cost}, which accounts for projecting the input and evaluating its Hermite features, is subleading in the regime considered. The dominant contribution becomes
\begin{equation}
    O\left(N_F^3+\Nt N_F^2\right) \, .
\end{equation}
Additional computational costs arise from the selection of the ridge parameter $\lambda$, as described in Appendix~\ref{app:details}.

\section{Details on the limited-capacity experiments}
\label{app:lim_cap_details}

In knowledge distillation~\cite{hinton2015distilling}, a small \emph{student} network is trained to reproduce the outputs of a \emph{teacher} model, in addition to the labels. We denote the student logits by $f_\theta(x)$, as in Sec.~\ref{sec:meth}, and the teacher logits by $f_{\rm t}(x)$. Both are converted into probabilities over the classes using the softmax function $\sigma$ at a temperature $T_{\rm KD}$,
\begin{equation}
    q(x) ~=~ \sigma\!\left(f_\theta(x)/T_{\rm KD}\right) \, , \qquad
    q_{\rm t}(x) ~=~ \sigma\!\left(f_{\rm t}(x)/T_{\rm KD}\right) \, .
\end{equation}
For $T_{\rm KD}=1$, these are the usual output probabilities, while for $T_{\rm KD}>1$ they are softened: the probability of the most likely class decreases, and the relative probabilities of the other classes become more visible. These soft targets carry information that the one-hot labels do not, namely which incorrect classes the teacher considers similar to the correct one. The discrepancy between student and teacher is measured by the Kullback--Leibler divergence
\begin{equation}
    {\rm KL}\!\left(q_{\rm t}\,\middle\|\,q\right)
    ~=~ \sum_{a=1}^{d_{\rm out}} q_{{\rm t},a}\,
    \log\frac{q_{{\rm t},a}}{q_a} \, ,
\end{equation}
which is non-negative and vanishes only when the two distributions coincide. Up to a term that does not depend on the student, it equals the cross-entropy between the soft targets $q_{\rm t}$ and the student probabilities $q$. The student is then trained using the loss
\begin{equation}
    {\cal L}_{\rm KD} ~=~
    \sum_{s=1}^{\Nt}\left[
    \beta\,T_{\rm KD}^2\,
    {\rm KL}\!\left(q_{\rm t}(x^{(s)})\,\middle\|\,q(x^{(s)})\right)
    -(1-\beta)\,y^{(s)}\cdot
    \log\sigma\!\left(f_\theta(x^{(s)})\right)
    \right] \, ,
\end{equation}
where the second term is the usual cross-entropy with the labels, evaluated at unit temperature, and $\beta\in[0,1]$ weights the soft targets against the labels. The factor $T_{\rm KD}^2$ is conventionally included to compensate for the change in gradient scale associated with the distillation temperature. In our experiments, the wide teacher is the CNN of Sec.~\ref{sec:exp} with width $w=64$, trained conventionally on the same training set. When distilling the Hermite predictor, the teacher logits are $f_{\rm t}(x)=\tau f_{\rm H}(x)$, with $f_{\rm H}$ and $\tau$ constructed as in Appendix~\ref{app:details}, and the student is the conventional CNN with logits~$f_\theta(x)$.

The distillation hyperparameters, namely the temperature $T_{\rm KD}\in\{2,4,8\}$ and the weight $\beta\in\{0.1,0.5,0.9\}$, are selected according to validation accuracy for a single seed, at the widths $w\in\{1,4,8,16,27\}$. For the width shown in Fig.~\ref{fig:capacity}, we use the configuration selected at the nearest of these widths.

\end{document}